\def\SceneIFOPreprint{1}

\documentclass[10pt,twocolumn,letterpaper]{article}

\ifdefined\SceneIFOPreprint
  \usepackage[pagenumbers]{cvpr}
\else
\usepackage[review]{cvpr}
\fi

\usepackage{tikz}
\usetikzlibrary{arrows.meta}
\usepackage{placeins}

\makeatletter
\@ifpackageloaded{lineno}{\@ifpackagelater{lineno}{2026/03/07}{}{\IfFormatAtLeastTF{2025-06-01}{\RemoveFromHook{build/column/before}[lineno]
\AddToHook{build/column/after}[lineno-compat]{\setbox\@outputbox\vbox to\ht\@outputbox{\boxmaxdepth\@maxdepth
\protected@write\@auxout{}{\string\def\string\@LN@column{\if@firstcolumn1\else2\fi}}\unvbox\@outputbox
}}}{}}}{}
\makeatother

\usepackage[expansion=false]{microtype}

\definecolor{cvprblue}{rgb}{0.21,0.49,0.74}
\usepackage[pagebackref,breaklinks,colorlinks,allcolors=cvprblue]{hyperref}

\def\confName{CVPR}
\def\confYear{2027}

\title{Beyond Plausible Motion: Interaction-Feedback Optimization for Scene-Aware Human Motion Generation}

\author{Haohan Zhang\quad Xingyu Dai\quad Chenghao Xu\quad Yukuan Min\quad Xu Yang\quad Cheng Deng\\
Hohai University, College of Information Science and Engineering
}

\ifdefined\SceneIFOPreprint
  \hypersetup{
    pdftitle={Beyond Plausible Motion: Interaction-Feedback Optimization for Scene-Aware Human Motion Generation},
    pdfauthor={Haohan Zhang, Xingyu Dai, Chenghao Xu, Yukuan Min, Xu Yang, Cheng Deng}
  }
\fi

\begin{document}
\maketitle
\begin{abstract}
Human--scene interaction (HSI) synthesis aims to generate natural human motion that accomplishes intended actions while respecting scene geometry.
However, motions that resemble reference trajectories may still miss target surfaces, intersect surrounding objects, or accumulate errors during long-term generation.
We propose \textbf{SceneIFO}, a scene-aware continuous motion generation framework that learns from the interaction outcomes of its own trajectories.
SceneIFO combines a masked autoregressive motion prior with conditional diffusion and residual scene control to relate general motion dynamics to local geometry and interaction goals.
At its core, \emph{Interaction-feedback Optimization} (IFO) evaluates complete rollouts using complementary feedback on task completion, target contact, penetration, and temporal consistency.
Group-relative advantages guide continuous denoising updates, while reference-policy regularization and supervised replay constrain drift from the learned motion prior.
Feedback optimization is confined to training, retaining the learned sampling procedure at inference.
We evaluate navigation, sitting, lying, and long-term multi-action generation across synthetic and reconstructed scenes, examining interaction quality, motion semantics, diversity, and efficiency.
More visualizations are available on our \href{https://anonymous.4open.science/r/SceneIFO-CVPR2027/}{project page}.
\end{abstract}

\section{Introduction}
\label{sec:intro}

Human--scene interaction (HSI) generation synthesizes natural human motions that accomplish intended actions in 3D environments, with applications in character animation and interactive agents~\cite{wang2022humanise,wang2024affordmotion}.
Successful interaction requires motion to respect scene geometry and establish appropriate contact with surrounding objects.
For example, sitting on a chair involves plausible locomotion and sitting poses, obstacle avoidance, body alignment, and stable support.
These requirements become more challenging in long-term generation, where successive actions must remain consistent with the environment and previously generated motion.

Existing approaches learn scene--motion relationships from paired interaction data~\cite{wang2022humanise,wang2024affordmotion} or adapt general motion priors to scene conditions~\cite{cho2025sceneadapt}.
Other methods introduce geometric guidance during diffusion sampling~\cite{huang2023scenediffuser,gong2026dip} or noise-space control over pretrained generators~\cite{zhao2025dartcontrol}.
HSI-GPT2~\cite{wang2026hsigpt2} explores interaction-feedback learning through a discrete motion policy.
Reference fitting does not directly optimize a model's own interaction outcomes, while sampling-time guidance adjusts individual outputs without updating the generator.

\begin{figure*}[t]
  \centering
  \includegraphics[width=\textwidth]{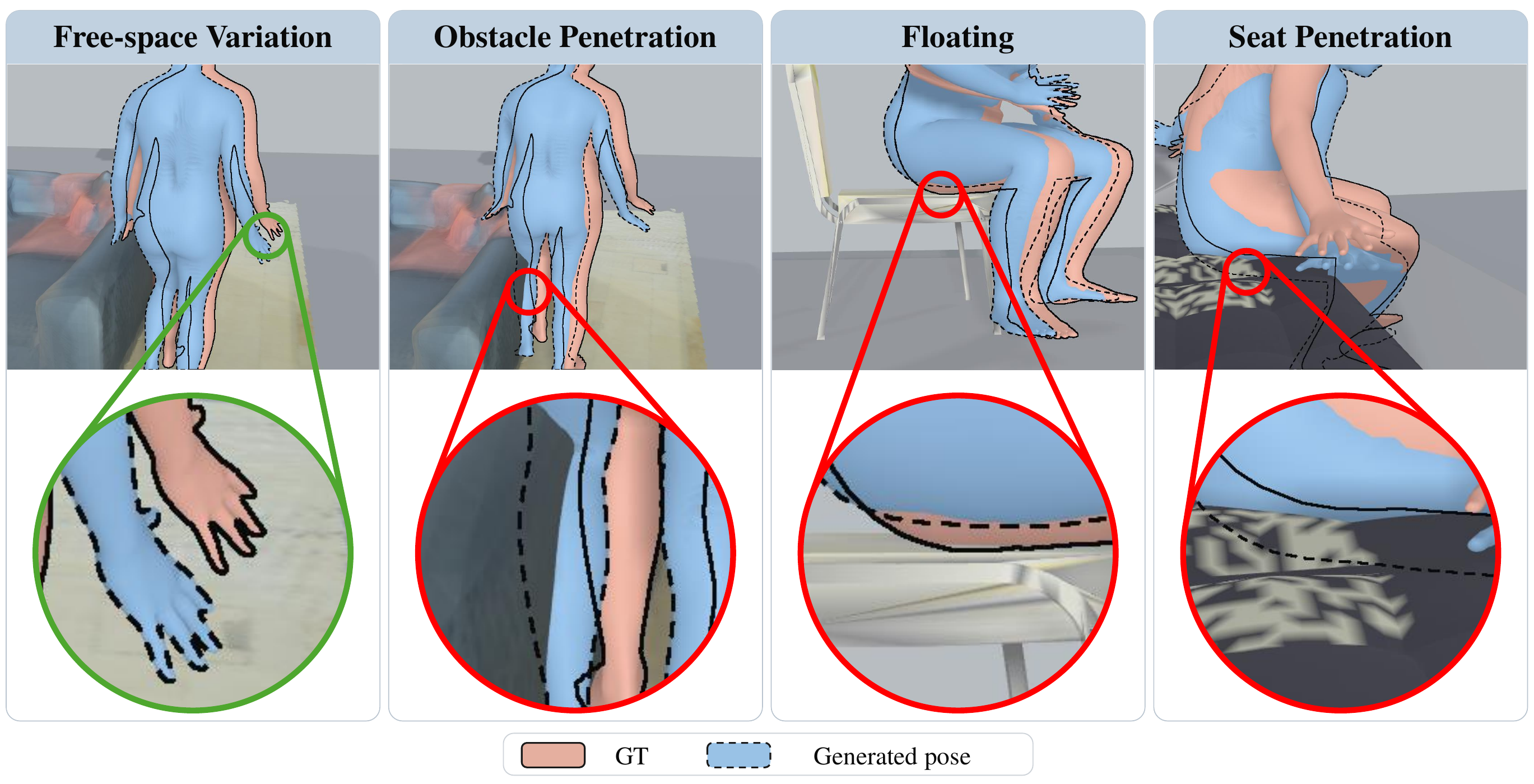}
  \caption{\textbf{Motion error and interaction quality.}
  Similar deviations from reference motion may preserve an interaction in free space but cause penetration or invalid contact near obstacles or support surfaces.}
  \label{fig:interaction-motivation}
\end{figure*}

The key challenge is the discrepancy between motion similarity and interaction quality.
As illustrated in \Cref{fig:interaction-motivation}, similar motion deviations can be inconsequential in free space yet cause penetration or invalid support near scene objects.
A plausible final pose also does not guarantee that the preceding trajectory avoids collisions or maintains appropriate contact.
Such errors matter in long-term generation because each sampled block determines the initial state of subsequent interactions.
Learning from generated trajectories must therefore account for completion, geometric compatibility, and temporal consistency while limiting drift in action semantics and diversity.

We propose \textbf{SceneIFO} to incorporate these interaction outcomes into the training of a scene-conditioned continuous motion generator.
To learn general motion dynamics, \emph{Masked Motion Generation} (MMG) combines masked autoregressive modeling with a conditional diffusion head over continuous motion tokens~\cite{meng2024rethinking}.
\emph{Scene-conditioned Control} (SCC) relates this prior to scene geometry and interaction goals through residual conditioning.
Building on the generator, \emph{Interaction-feedback Optimization} (IFO) evaluates complete rollouts for completion, contact, penetration, and temporal consistency, then uses group-relative advantages to refine continuous denoising decisions.
Reference-policy regularization and supervised replay anchor these updates to the learned motion prior.
Interaction feedback thus shapes the sampling policy during training, without additional feedback optimization at inference.

Our main contributions are summarized as follows:
\begin{itemize}
    \item To reconcile general motion dynamics with local interaction requirements, we develop SceneIFO, combining continuous masked motion generation with residual scene and goal control.
    \item To learn from errors encountered during generation, we introduce IFO, which uses complete-rollout outcomes to optimize continuous denoising decisions while regularization and replay constrain motion drift.
    \item We evaluate navigation, sitting, lying, and long-term generation across synthetic and reconstructed scenes to examine interaction quality jointly with motion semantics, diversity, and efficiency.
\end{itemize}

\section{Related Work}
\label{sec:related}

\subsection{Human Motion Synthesis.}
Motion generators capture temporal dependencies in different representations.
MDM denoises motion sequences with geometric supervision on joint positions, velocities, and foot contacts~\cite{tevet2023mdm}.
MLD performs diffusion in learned motion latents~\cite{chen2023executing}, while T2M-GPT autoregressively predicts quantized motion codes~\cite{zhang2023generating}.
MoMask uses masked base-token prediction and residual prediction in a residual vector-quantized representation~\cite{guo2024momask}.
MaskGIT and MAGE use iterative parallel decoding of masked image tokens~\cite{chang2022maskgit,li2023mage}.
Continuous masked autoregressive models replace discrete token classification with a conditional diffusion density~\cite{li2024mar,meng2024rethinking}, distinguishing context modeling from sample generation.
TEACH composes actions using past motion~\cite{athanasiou2022teach}.
DART generates successive history-conditioned motion primitives through text-conditioned latent diffusion~\cite{zhao2025dartcontrol}.

Controllable motion synthesis also incorporates spatial and semantic conditions.
OmniControl combines analytical spatial guidance with learned realism guidance to constrain global joint positions~\cite{xie2024omnicontrol}.
LINGO autoregressively generates motion from language, goals, history, and local scene observations~\cite{jiang2024lingo}.

\subsection{Scene-aware Motion Synthesis.}
Scene-aware methods incorporate interaction constraints through conditioning or sampling guidance.
POSA models body--scene contact~\cite{hassan2021populating}; COINS composes action--object specifications for body placement~\cite{zhao2022compositional}.
HUMANISE aligns captured motions with indoor scenes and generates SMPL-X motion from scene and language conditions~\cite{wang2022humanise}.
Afford-Motion predicts joint-related scene affordances as intermediate motion conditions~\cite{wang2024affordmotion}, while SceneDiffuser combines scene-conditioned diffusion with geometric and goal-directed sampling objectives~\cite{huang2023scenediffuser}.

Occupancy-based methods explicitly encode surrounding geometry.
MOB trains an autoregressive controller with complementary pseudo-scene occupancy constructed from motion trajectories~\cite{liu2024mob}.
SceneMI combines global occupancy and keyframe-centered local features for scene-aware motion in-betweening~\cite{hwang2025scenemi}.

Motion priors support hierarchical generation.
DIP guides a scene-agnostic diffusion prior with differentiable interaction objectives~\cite{gong2026dip}; SceneAdapt connects disjoint motion and scene datasets through keyframe modulation and scene adaptation~\cite{cho2025sceneadapt}.
InfBaGel updates dynamic scene context during iterative interaction refinement~\cite{zou2026infbagel}.

PhysDiff projects diffusion samples through simulation~\cite{yuan2023physdiff}, while TokenHSI unifies physics-based interaction skills with task tokens~\cite{pan2025tokenhsi}.
ReinDiffuse optimizes motion diffusion with physical rewards~\cite{han2025reindiffuse}; MotionRFT uses multidimensional rewards and stepwise fine-tuning~\cite{tan2026motionrft}.
HSI-GPT2 separates semantic planning from motion refinement through dual-granularity token prediction and scene-conditioned diffusion~\cite{wang2026hsigpt2}.
Reinforcement training updates the motion-token policy while keeping the diffusion refiner fixed.
SceneIFO optimizes continuous denoising transitions within framewise masked generation, using complete rollouts to assess task completion, target contact, and trajectory errors.

\section{Method}
\label{sec:method}

\begin{figure*}[t]
  \centering
  \includegraphics[width=\textwidth]{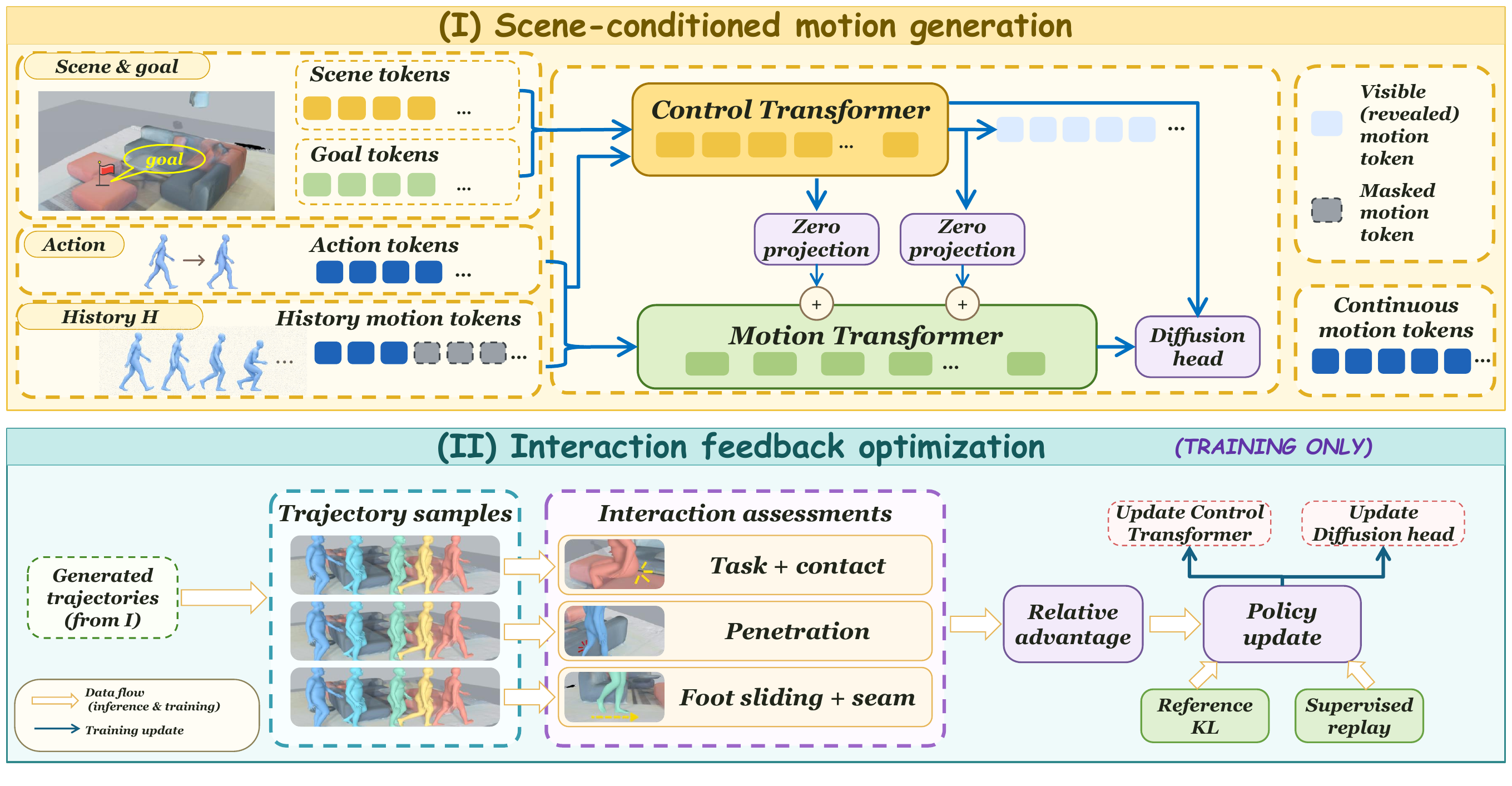}
  \caption{\textbf{SceneIFO overview.}
  (I) Scene and goal conditioning guide continuous motion generation.
  (II) During training, interaction feedback provides relative advantages for policy updates, with reference-policy KL regularization and supervised replay.}
  \label{fig:method-overview}
\end{figure*}

SceneIFO trains motion sampling using the interaction outcomes of generated trajectories.
As shown in \Cref{fig:method-overview}, a general motion prior is adapted to scene geometry before feedback refines its sampling decisions.

\subsection{Problem Formulation}
\label{sec:preliminary}

To evaluate body geometry, we represent each motion frame with 69 parameters~\cite{gong2026dip},
\begin{equation}
 m_t=[\boldsymbol\omega_t,\boldsymbol\theta_t,\mathbf p_t]
 \in\mathbb R^{3+63+3},
 \label{eq:motion69}
\end{equation}
where $\boldsymbol\omega_t$ is the global axis-angle orientation, $\boldsymbol\theta_t$ contains the rotations of 21 body joints, and $\mathbf p_t$ is the SMPL-X translation parameter.
For fixed body shape $\boldsymbol\beta$ and hand and facial parameters, SMPL-X~\cite{pavlakos2019smplx} maps the frame to body vertices $\mathbf V_t$ and joints $\mathbf J_t$.
Motion, geometry, and targets share a history-anchored frame (pelvis at the origin, heading $+y$, $z$ upward), with the body-model pelvis offset included in translation.

Given history $\mathbf H=(m_{-H+1},\ldots,m_0)$, action $a$, scene geometry $\mathcal G$, and target specification $g$, the future motion block $\mathbf M=(m_1,\ldots,m_T)$ follows
\begin{equation}
 \mathbf M\sim p_\vartheta(\mathbf M\mid\mathbf H,a,g,\mathbf S),
 \qquad \mathbf S=E_s(\mathcal G;\mathbf A_H).
 \label{eq:problem}
\end{equation}
Here, $\mathbf A_H$ denotes this frame; $\mathbf S\in\mathbb R^{N_s\times d_s}$ supplies spatial control features, while feedback queries $\mathcal G$ directly.
Target $g$ specifies an object and goal location or interaction region, independently of future ground-truth motion.
We learn motion dynamics from scene-agnostic $\mathcal D_m=\{(\mathbf M,a)\}$ and adapt on paired interactions $\mathcal D_s=\{(\mathcal G,\mathbf H,a,g,\mathbf M)\}$.
Long-term generation appends each predicted block to history and updates the local frame without accessing future reference frames.

\subsection{Masked Motion Generation (MMG)}
\label{sec:motion-mar}

To learn temporal dependencies without discretizing body parameters, MMG separates context modeling from continuous token sampling~\cite{li2024mar}.
Each frame is normalized using training-set statistics: $z_j=\mathcal N(m_j)\in\mathbb R^{69}$, $\mathbf Z=(z_1,\ldots,z_N)$, and $N=T$.
A linear projection embeds tokens for a Transformer conditioned on action, observed history, and revealed future frames.
A conditional diffusion head then models missing tokens in their original 69-dimensional space.
For an ordered partition $\Omega=(I_1,\ldots,I_K)$, prediction of group $I_k$ observes positions $V_k=\bigcup_{h<k}I_h$.
The resulting context is $h_{kj}=f_\theta(\mathbf Z_{V_k},\Omega,c_m)_j$, with $c_m=(a,\mathcal N(\mathbf H))$.
Writing $c=c_m$, this separates the motion distribution into
\begin{equation}
 p(\mathbf Z\mid c,\Omega)
 =\prod_{k=1}^{K}\prod_{j\in I_k}
 p_\psi(z_j\mid h_{kj}).
 \label{eq:mar-factor}
\end{equation}
Revealed groups update context on either temporal side within a block; completed blocks extend motion history.

For a target token $z_j$, diffusion level $q$ gives $z_j^q=\sqrt{\bar\alpha_q}z_j+\sqrt{1-\bar\alpha_q}\,\epsilon$, where $\epsilon\sim\mathcal N(0,I)$ and $\bar\alpha_q$ is the cumulative signal coefficient~\cite{ho2020denoising}.
Noise prediction jointly trains the conditional density and context network:
\begin{equation}
 \mathcal L_{\mathrm{MAR}}=
 \mathbb E\!\left[
 \frac{1}{|I_k|}\sum_{j\in I_k}
 \|\epsilon-\epsilon_\psi(z_j^q,q,h_{kj})\|_2^2
 \right],
 \label{eq:mar-loss}
\end{equation}
The expectation spans motions, masks, diffusion levels, and Gaussian noise.
Visible future tokens come from reference sequences during training and sampled groups during generation; action and observed history condition both.
Inverse normalization converts completed tokens to body-motion parameters.

\subsection{Scene-conditioned Control (SCC)}
\label{sec:scene-control}

Scene geometry constrains the paths and contacts available to the motion prior.
Inspired by residual spatial conditioning~\cite{zhang2023controlnet,gong2026ssomotion}, SCC adapts the prior through a parallel control branch.
Motion features query the goal direction, then attend to the scene with this direction-aware query.
Action and observed history condition both streams; available history, direction, and scene responses enter the controller input.
Its layerwise features adjust the motion backbone through zero-initialized residual projections:
\begin{equation}
 \mathbf H^{l+1}=F_\theta^l(\mathbf H^l)+Z_\eta^l(\mathbf B^{l+1}).
 \label{eq:scene-control}
\end{equation}
Here, $\mathbf H^l$ is the main-stream context, $\mathbf B^{l+1}$ is the corresponding control feature, and $Z_\eta^l$ is a residual projection; $\eta$ collects scene-encoder and control-branch parameters.
Zero initialization preserves the pretrained context initially, allowing spatial control to be learned as a residual adjustment.
Shared position indexing and control queries refreshed after each reveal group supply scene-conditioned context to the diffusion head.

History cues align observed joint positions with history tokens.
Goal hints measure pelvis-to-goal displacement for navigation and body-anchor-to-region displacement for contact actions.
After norm clipping, three-vectors repeat over 22 joint slots (66 dimensions) before projection into eight direction key/value groups.
Depth, color, and semantic scene features are separately encoded and pooled, then concatenated and projected into eight scene key/value groups.
We jointly adapt the context model, diffusion head, scene encoder, and control branch on $\mathcal D_s$ with $\mathcal L_{\mathrm{MAR}}$.

\subsection{Interaction-feedback Optimization (IFO)}
\label{sec:feedback}

Generated histories may diverge from reference histories.
IFO therefore refines continuous sampling using complete interaction outcomes.
A rollout $\widetilde{\mathbf M}$ concatenates $B$ generated blocks with $T_e$ valid frames, updating history after each block.
Early decisions can affect later contact or continuity, so feedback covers the approach, interaction, and block transitions.

\paragraph{Continuous sampling policy.}
To connect rollout outcomes to the decisions that produced them, we treat reverse diffusion transitions as a stochastic policy~\cite{black2024ddpo}.
The state $s_\ell$ contains initial conditions $\mathcal C=(\mathcal G,\mathbf H_0,a,g)$, current history and coordinate frame, visible and noisy motion tokens, and sampling indices.
The action $u_\ell$ is the next denoising state of the current token group.
With a fixed mask schedule $\Omega$, the trajectory distribution is
\begin{equation}
 \begin{split}
 \pi_\vartheta(u_\ell\mid s_\ell)&=\mathcal N(\mu_\vartheta(s_\ell),\sigma_q^2I),\\
 P_\vartheta(\tau\mid\mathcal C,\Omega)&=p_0(\xi)\prod_\ell\pi_\vartheta(u_\ell\mid s_\ell).
 \end{split}
 \label{eq:latent-policy}
\end{equation}
Here, $\mu_\vartheta$ is the conditional DDPM reverse mean, and $p_0$ describes the initial Gaussian noise across blocks and groups.
Each policy recomputes scene features from the matched geometric state.
Fixed positive variance $\sigma_q^2$ in every reverse transition, including the final one, makes transition likelihoods defined for policy updates.

\paragraph{Interaction-outcome feedback.}
Feedback must capture both the final interaction and errors along the trajectory.
We evaluate scene-frame SMPL-X geometry using completion, progress, and terminal contact rewards, together with penalties for penetration, foot skating, and discontinuities (\cref{tab:ablation}):
\begin{equation}
 \begin{split}
 R={}&\lambda_s b_{\mathrm{succ}}+\lambda_g r_{\mathrm{prog}}
      +\lambda_c\chi_a\bar C\\
    &-\lambda_p e_{\mathrm{pen}}
      -\lambda_f e_{\mathrm{skate}}-\lambda_h e_{\mathrm{seam}}.
 \end{split}
 \label{eq:reward}
\end{equation}
For sitting and lying, $\bar C$ measures terminal-window coverage of the admissible target surface by action-relevant body regions, requiring body--surface distance below $\delta_c$ and signed distance $d_{\mathcal G}\geq-\varepsilon_p$.
The switch $\chi_a$ enables contact feedback for these actions and disables it for navigation and standing up.
Progress is $r_{\mathrm{prog}}=\operatorname{clip}((D_0-D_{T_e})/\ell_g,-1,1)$, where $D_t$ is horizontal pelvis-to-goal distance for navigation or body-anchor distance to the target region for contact actions.

Penetration averages $([-d_{\mathcal G}(v_t)-\varepsilon_p]_+/\ell_p)^2$ over body vertices and frames throughout the rollout; signed distance is positive outside scene solids.
Foot-skating averages squared horizontal foot velocity near the floor; seam error measures squared velocity jumps at block boundaries, both normalized by $v_0^2$.
Boundary velocity estimates use at least two preceding frames, and reward weights are nonnegative.
Terminal success requires
\begin{equation}
 \begin{split}
 b_{\mathrm{succ}}={}&\mathbb I[D_{T_e}<\delta_g]\,
 \mathbb I[p_{\max}<\delta_p]\,P_a\\
 &\cdot\big(1-\chi_a+\chi_a\mathbb I[\bar C>\kappa_c]\big).
 \end{split}
 \label{eq:success}
\end{equation}
Here, $p_{\max}=\max_{t,v}[-d_{\mathcal G}(v_t)]_+$ and $P_a=P_a(\mathbf H_0,\widetilde{\mathbf M};g)$ checks action-specific completion: target arrival for navigation, seat-relative pelvis and body configuration for sitting, a seated-to-upright transition for standing up, and a near-horizontal trunk at the support for lying.
The peak-penetration gate withholds completion reward for excessive intersections, while the dense penalty grades penetration over vertices and frames.
Temporal penalties cover foot motion and block transitions beyond terminal contact.

\paragraph{Feedback-guided policy update.}
We compare $G$ independent rollouts under shared initial conditions, horizon, and mask schedule.
Their group-relative advantages are $\widehat A_i=(R_i-\overline R)/(s_R+\varepsilon_A)$~\cite{shao2024deepseekmath,yue2025rlpf}, where $\overline R$ and $s_R$ are group reward mean and standard deviation, and $\varepsilon_A>0$ stabilizes normalization.
The transition likelihood ratio $\rho_{i\ell}=\pi_\vartheta(u_{i\ell}\mid s_{i\ell})/\pi_{\mathrm{old}}(u_{i\ell}\mid s_{i\ell})$ gives the clipped objective~\cite{schulman2017ppo,black2024ddpo}
\begin{equation}
 J_{\mathrm{clip}}=\mathbb E_{i,\ell}\!\left[\min\!\left(\rho_{i\ell}\widehat A_i,[\rho_{i\ell}]_{1-\epsilon_c}^{1+\epsilon_c}\widehat A_i\right)\right].
 \label{eq:ppo}
\end{equation}
Here, $[x]_a^b$ clips $x$ to $[a,b]$.
Each denoising transition shares the rollout advantage, linking outcome feedback to continuous sampling.
To anchor optimization to the motion prior, we fix the scene-adapted context model and update scene adapters and diffusion head, $\vartheta=(\eta,\psi)$, with regularization against the frozen supervised policy and replay:
\begin{equation}
 \begin{split}
 \mathcal L_{\mathrm{feedback}}={}&-J_{\mathrm{clip}}
 +\lambda_{\mathrm{KL}}\mathbb E_s
 D_{\mathrm{KL}}(\pi_\vartheta\|\pi_{\mathrm{ref}})\\
 &+\lambda_{\mathrm{sup}}\mathcal L_{\mathrm{MAR}}^{\mathrm{scene}}.
 \end{split}
 \label{eq:feedback-loss}
\end{equation}
KL constrains Gaussian-transition drift at matched states, while replay fits reference scene-conditioned motions; together they constrain changes in motion semantics and diversity.
At inference, the learned policy samples blocks autoregressively and transforms them into scene coordinates without further feedback updates.

\FloatBarrier
\section{Experiments}
\label{sec:experiments}
\setlength{\textfloatsep}{12pt plus 1pt minus 2pt}
\setlength{\floatsep}{8pt plus 1pt minus 1pt}
\setlength{\intextsep}{10pt plus 1pt minus 1pt}
\setlength{\dbltextfloatsep}{12pt plus 1pt minus 2pt}

\subsection{Experimental Setup}
\label{sec:exp-setup}
\label{sec:datasets}

\paragraph{Datasets.}
We learn the scene-agnostic motion prior from AMASS~\cite{mahmood2019amass}, using temporal action annotations from BABEL~\cite{punnakkal2021babel} and HumanML3D~\cite{guo2022humanml3d}.
Sequences are converted to the 69D representation, aligned to their initial body frame, resampled to 30 FPS, and segmented into 30-frame clips with a five-frame stride.
Source motions are partitioned before window extraction, overlapping annotations remain in the same partition, and normalization uses training data.
For scene adaptation and feedback training, HUMANISE~\cite{wang2022humanise} supplies motions aligned with ScanNet~\cite{dai2017scannet} scenes; we retain its scene-disjoint split.
Geometry, appearance, and semantics are processed at a 4\,cm voxel resolution, with the same scene inputs and motion interface across generator variants.

\paragraph{Evaluation protocol.}
Navigation and atomic interactions use the synthetic DIMOS environments~\cite{zhao2023dimos}, constructed from ShapeNet furniture~\cite{chang2015shapenet}.
Sitting and lying use a ten-furniture benchmark, with 30 matched initial-state--target cases per action; each target must support the requested action.
Navigation uses 30 shared start--goal cases.
Each method generates one primary rollout per case, without best-sample selection.
We match initial body states, goals, target objects, and rollout limits, and document method-specific auxiliary controls.

Long-term evaluation uses 30 sequences per dataset in reconstructed PROX~\cite{hassan2019prox} and Replica~\cite{straub2019replica} scenes, each ordered as navigation, sitting, standing up, and lying.
Each instruction specifies an action and target object or region; generated blocks update subsequent history without resets to reference poses.
These scenes are excluded from adaptation and feedback training, and no further parameter updates are made during evaluation.
Percentages are rounded to one decimal after aggregation.

All ablation metrics are macro-averaged over sitting and lying, using 30 matched cases per action.
SR and action accuracy use the same pre-designated primary rollout per case and are aggregated from unrounded per-action fractions.

\paragraph{Baselines.}
Navigation baselines are SAMP~\cite{hassan2021samp}, GAMMA~\cite{zhang2022gamma}, DIMOS~\cite{zhao2023dimos}, spatially controlled OmniControl~\cite{xie2024omnicontrol}, and SSOMotion~\cite{gong2026ssomotion}; interaction and long-term comparisons use the subsets in their tables.

\paragraph{Evaluation metrics.}
For navigation, we report final goal distance (Dist., m), foot contact score (Foot), walkable-area occupancy (Walk.), task duration (Time, s), and success rate (SR, \%)~\cite{zhao2023dimos}.
Foot contact accounts for foot height and sliding; Walk. averages the fraction of body vertices whose ground-plane projections lie inside the navigation mesh over valid frames and rollouts.
Duration is simulated motion time to arrival or timeout.

For sitting and lying, metrics cover the approach and interaction: duration (s), terminal target-surface coverage (Contact, \%), and the temporal mean and maximum of summed negative body-vertex object-SDF magnitudes (Pen.\ mean/max, m)~\cite{zhao2023dimos}.
These aggregate penetration statistics differ from the peak single-vertex depth used to determine success in \cref{eq:success}.
Contact averages terminal-window coverage $\bar C$ over rollouts; SR uses the action-specific completion and penetration gates in \cref{sec:feedback}.

Long-term subtask SR (Step, \%) divides completed instructions by 120; complete-sequence SR (Seq., \%) divides fully completed sequences by 30.
Unfinished instructions, including those not reached after early termination, count as failures.
Seam is the mean norm of the velocity jump at shared 30-frame reporting boundaries (m/s).
Action accuracy (Act., \%) uses a classifier trained on the training partition of labeled motions and fixed across variants; average pairwise joint distance (APD, m) measures diversity under matched conditions~\cite{wang2022humanise}.
APD averages the ten pairwise distances among five independent rollouts for each of the 60 conditions; the four additional draws are used only for diversity evaluation.

\paragraph{Timing protocol.}
We measure end-to-end latency and peak GPU memory for a 30-frame block at batch size one after warm-up.
Timing includes scene encoding, motion-token sampling, inverse normalization, and coordinate conversion, with rendering excluded.

\subsection{Comparison with Existing Methods}
\label{sec:comparisons}

\paragraph{Scene navigation.}
\label{sec:navigation}
\Cref{tab:navigation} shows that our method ties the highest SR and lowest goal distance with SSOMotion, with a higher foot contact score.
DIMOS retains the highest Foot score and jointly highest walkable-area occupancy, while OmniControl has the shortest duration.
Foot contact evaluates ground contact during motion, whereas walkable occupancy evaluates the route relative to obstacles.

\begin{figure}[!t]
 \centering
 \includegraphics[width=\columnwidth]{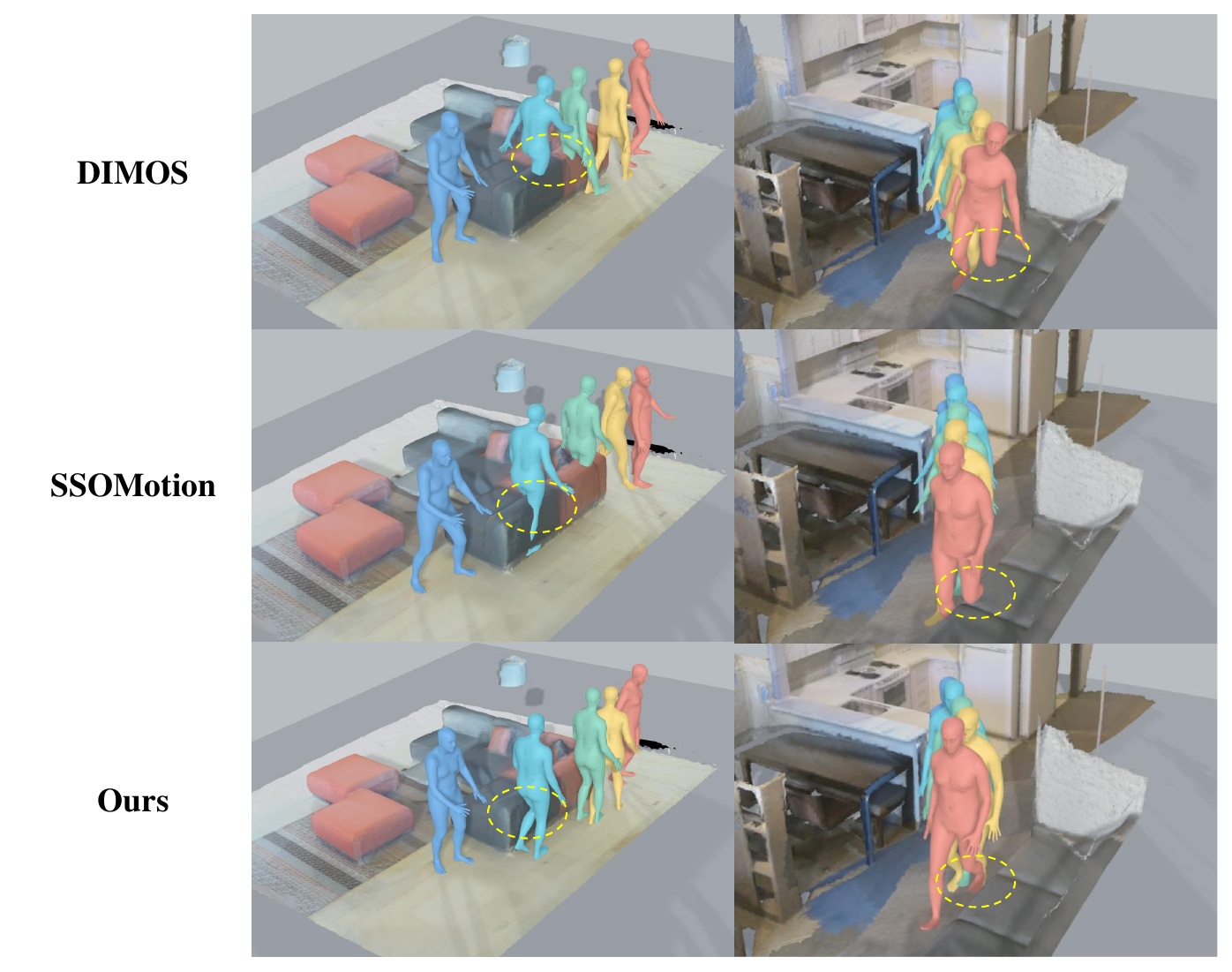}
 \caption{Navigation in reconstructed indoor scenes.}
 \label{fig:qualitative-navigation}
\end{figure}

\begin{table}[!htbp]
 \centering
 \caption{Scene navigation in cluttered environments.}
 \label{tab:navigation}
 \small
 \setlength{\tabcolsep}{3pt}
 \begin{tabular*}{\columnwidth}{@{\extracolsep{\fill}}lccccc@{}}
  \toprule
  Method & Dist.$\downarrow$ & Foot$\uparrow$ & Walk.$\uparrow$ & Time$\downarrow$ & SR$\uparrow$ \\
  \midrule
  SAMP & 0.14 & 0.84 & 0.94 & 5.97 & 73.3 \\
  GAMMA & 0.03 & 0.94 & 0.94 & 3.87 & 90.0 \\
  DIMOS & 0.04 & \textbf{0.99} & \textbf{0.95} & 6.43 & 90.0 \\
  OmniControl & 0.04 & 0.76 & 0.93 & \textbf{2.43} & 83.3 \\
  SSOMotion & \textbf{0.02} & 0.90 & \textbf{0.95} & 3.60 & \textbf{93.3} \\
  SceneIFO & \textbf{0.02} & 0.95 & 0.94 & 3.48 & \textbf{93.3} \\
  \bottomrule
 \end{tabular*}
\end{table}

\paragraph{Human--scene interaction.}
\label{sec:interaction}
In \cref{tab:interaction}, our method has the highest target-contact coverage and SR and the lowest mean penetration for both sitting and lying.
Stronger target coverage accompanies lower mean penetration, linking terminal placement with geometry along the movement.
SSOMotion has shorter action durations for both tasks and slightly lower maximum penetration for sitting, so average and maximum penetration do not improve together in every case.
Reporting both statistics exposes occasional severe intersections that an improved sequence average can obscure.

\begin{table}[!t]
 \centering
 \caption{Sitting and lying on the furniture benchmark.}
 \label{tab:interaction}
 \small
 \setlength{\tabcolsep}{3pt}
 \begin{tabular}{@{}lccccc@{}}
  \toprule
  Method & Time$\downarrow$ & \shortstack{Pen.\\mean$\downarrow$} & \shortstack{Pen.\\max$\downarrow$} & Contact$\uparrow$ & SR$\uparrow$ \\
  \midrule
  \multicolumn{6}{@{}l}{\textit{Sitting}} \\
  SAMP & 8.63 & 11.91 & 45.22 & 54.8 & 70.0 \\
  DIMOS & 4.09 & 1.91 & 10.61 & 78.6 & 86.7 \\
  SSOMotion & \textbf{3.45} & 1.83 & \textbf{6.78} & 81.9 & 90.0 \\
  SceneIFO & 3.58 & \textbf{1.59} & 6.92 & \textbf{85.4} & \textbf{93.3} \\
  \midrule
  \multicolumn{6}{@{}l}{\textit{Lying}} \\
  SAMP & 12.55 & 44.77 & 238.81 & 41.3 & 53.3 \\
  DIMOS & 4.20 & 9.90 & 44.61 & 65.8 & 80.0 \\
  SSOMotion & \textbf{3.69} & 5.74 & 40.48 & 71.6 & 83.3 \\
  SceneIFO & 3.82 & \textbf{5.26} & \textbf{36.74} & \textbf{76.8} & \textbf{90.0} \\
  \bottomrule
 \end{tabular}
\end{table}

\begin{figure}[!t]
 \centering
 \includegraphics[width=\columnwidth]{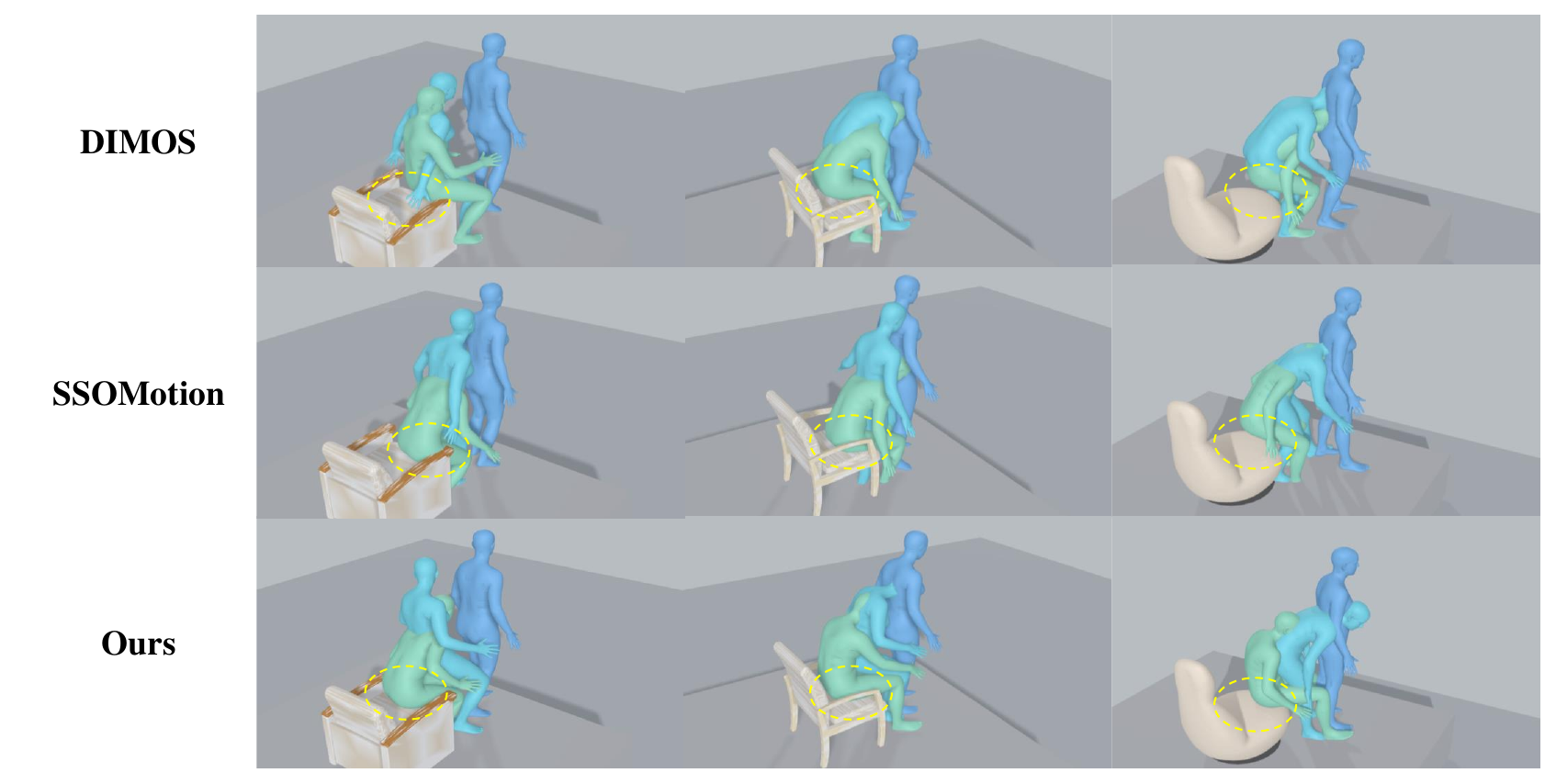}
 \caption{Sitting motions across different chair geometries.}
 \label{fig:qualitative-sitting}
\end{figure}

\begin{figure}[!t]
 \centering
 \includegraphics[width=\columnwidth]{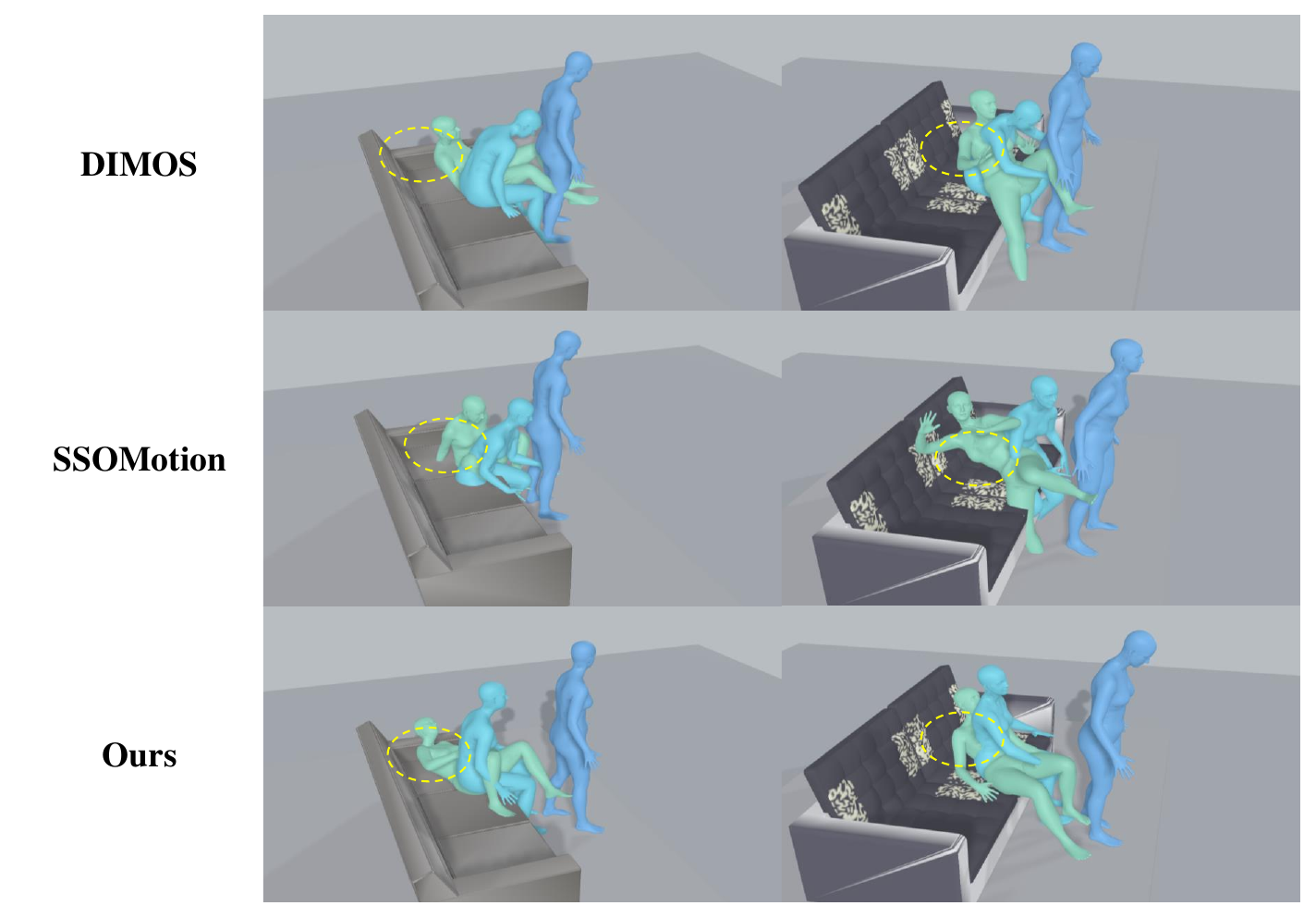}
 \caption{Lying motions across different sofa geometries.}
 \label{fig:qualitative-lying}
\end{figure}

\paragraph{Long-term motion synthesis.}
\label{sec:longterm}
\Cref{tab:longterm} shows higher subtask and complete-sequence SR and lower seam error for our method in both PROX and Replica.
Because later instructions inherit generated states, complete-sequence SR tests whether progress is sustained across action transitions; seam error assesses their continuity.
The generated sitting posture becomes the initial condition for standing up, whose end state in turn conditions the approach to lying.

\begin{table}[!htbp]
 \centering
 \caption{Long-term motion synthesis in PROX and Replica.}
 \label{tab:longterm}
 \small
 \setlength{\tabcolsep}{4pt}
 \begin{tabular*}{\columnwidth}{@{\extracolsep{\fill}}llccc@{}}
  \toprule
  Method & Scene & Step$\uparrow$ & Seq.$\uparrow$ & Seam$\downarrow$ \\
  \midrule
  DIMOS & PROX & 83.3 & 63.3 & 0.31 \\
  SSOMotion & PROX & 89.2 & 73.3 & 0.23 \\
  SceneIFO & PROX & \textbf{91.7} & \textbf{76.7} & \textbf{0.18} \\
  \midrule
  DIMOS & Replica & 80.8 & 60.0 & 0.28 \\
  SSOMotion & Replica & 86.7 & 70.0 & 0.21 \\
  SceneIFO & Replica & \textbf{90.0} & \textbf{73.3} & \textbf{0.19} \\
  \bottomrule
 \end{tabular*}
\end{table}

\begin{figure}[!t]
 \centering
 \includegraphics[width=\columnwidth]{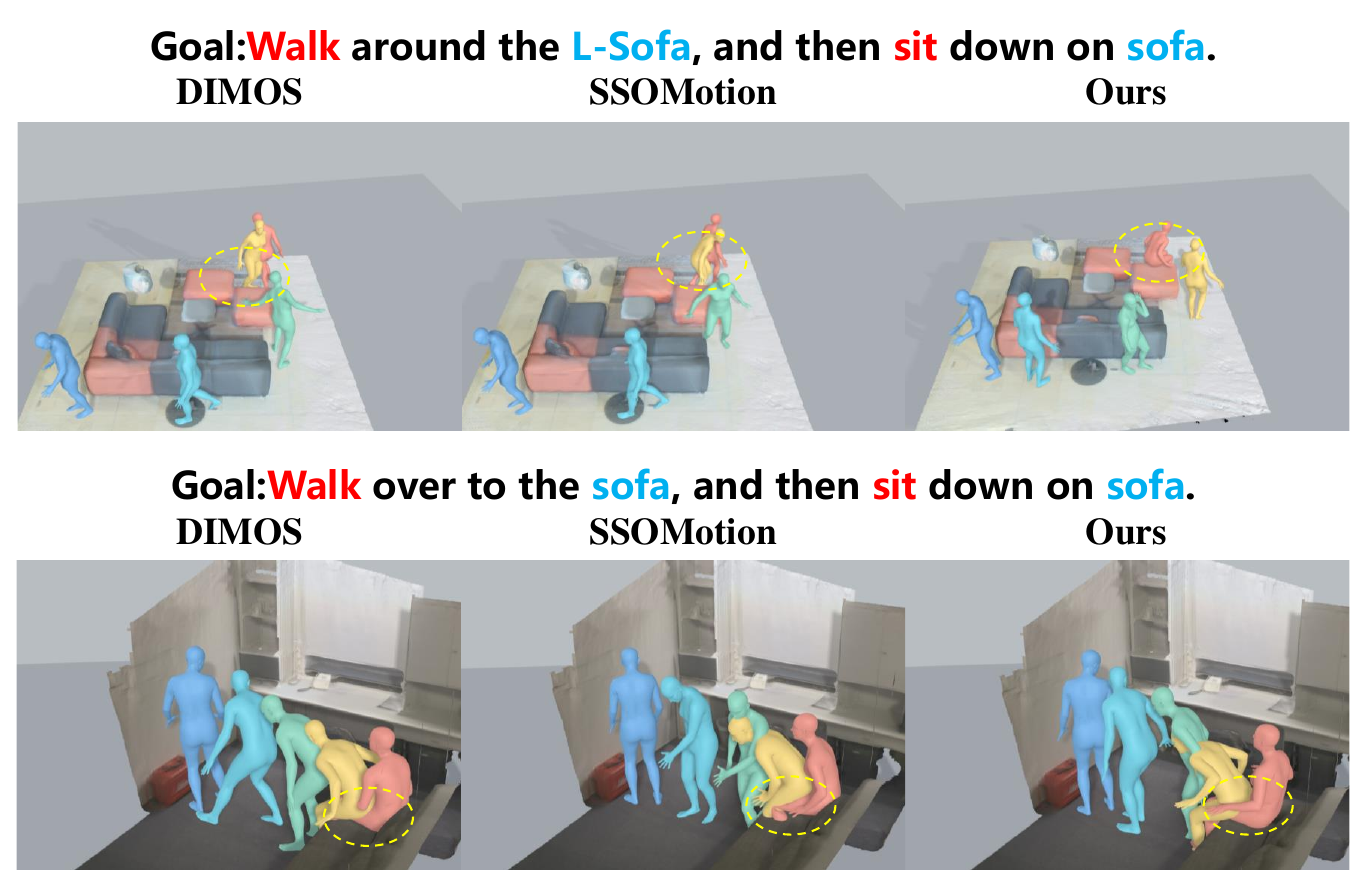}
 \caption{Instruction-conditioned motion synthesis in PROX scenes.}
 \label{fig:qualitative-prox}
\end{figure}

\begin{figure}[!t]
 \centering
 \includegraphics[width=\columnwidth]{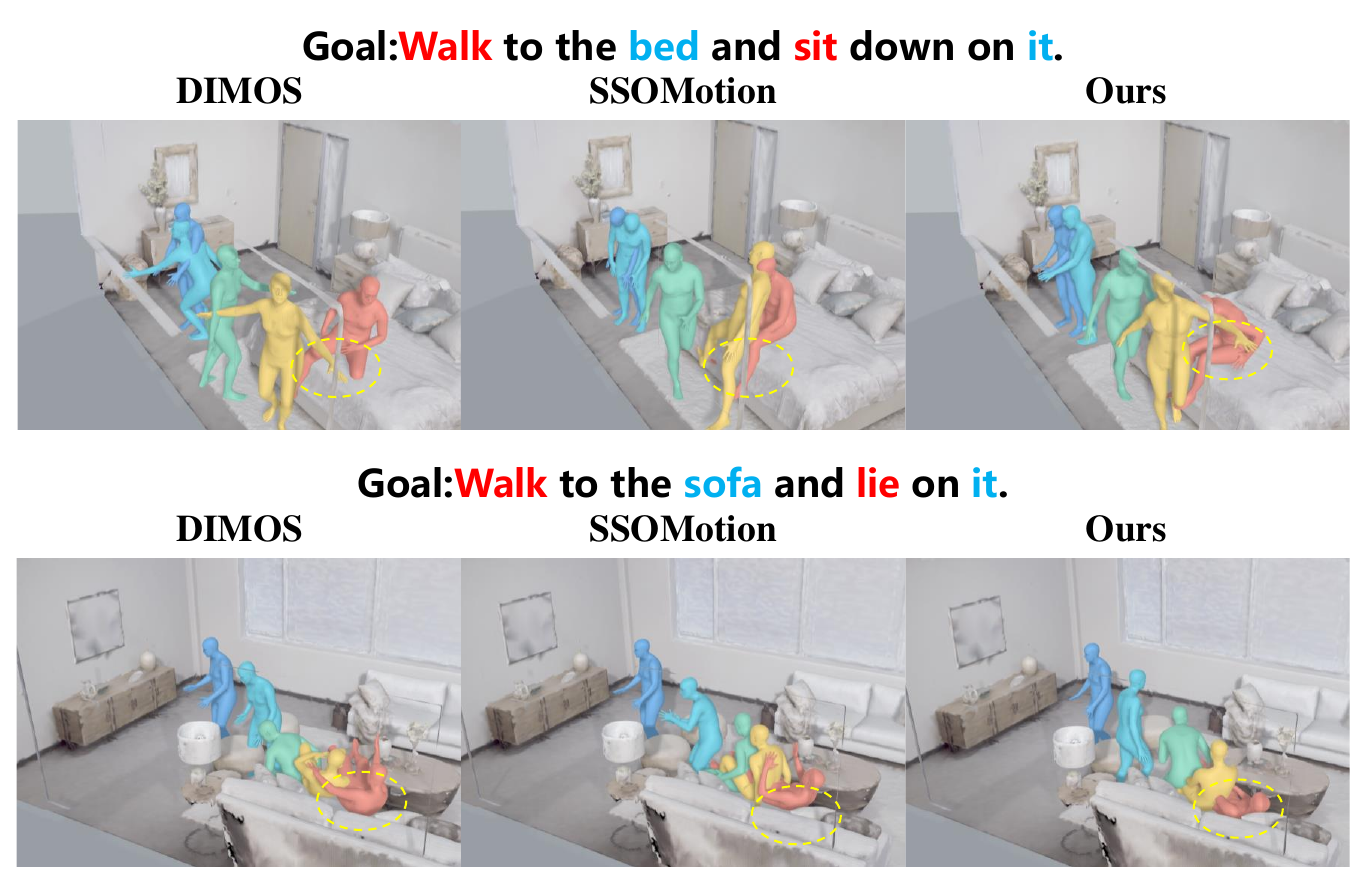}
 \caption{Instruction-conditioned motion synthesis in Replica scenes.}
 \label{fig:qualitative-replica}
\end{figure}

\subsection{Ablation Study}
\label{sec:ablation}

\paragraph{Motion generation and scene control.}
We compare MDM and MMG with matched scene features, goals, training data, and evaluation cases, disabling IFO and holding geometric sampling guidance fixed.
Scene-conditioned MMG has higher SR and contact under these controls (\cref{tab:ablation}).
Removing scene features retains action, history, and target direction but reduces completion and contact.
The target direction specifies a destination, while scene features describe obstacles along the approach and surfaces that can support the requested pose.
MMG also has higher action accuracy and APD than the matched MDM model.
Within MMG, removing scene features increases APD but lowers interaction scores, illustrating why diversity must be assessed together with scene compatibility.

\begin{table*}[!htbp]
 \centering
 \caption{Ablations of motion generation, scene conditioning, and interaction feedback.}
 \label{tab:ablation}
 \small
 \setlength{\tabcolsep}{6pt}
 \renewcommand{\arraystretch}{1.10}
 \begin{tabular*}{0.82\textwidth}{@{\extracolsep{\fill}}lcccccc@{}}
  \toprule
  Keys & SR$\uparrow$ & Contact$\uparrow$ & Pen.\ mean$\downarrow$ & Seam$\downarrow$ & Act.$\uparrow$ & APD$\uparrow$ \\
  \midrule
  \multicolumn{7}{@{}l}{\textit{Motion generator and conditioning}} \\[2pt]
  MDM + SCC, no IFO & 81.7 & 72.6 & 4.68 & 0.27 & 91.7 & 0.38 \\
  MMG + goal/history, no scene & 68.3 & 57.9 & 8.42 & 0.22 & \textbf{95.0} & \textbf{0.49} \\
  MMG + SCC, no IFO & 85.0 & 76.3 & 4.11 & 0.20 & \textbf{95.0} & 0.45 \\
  SceneIFO (full) & \textbf{91.7} & \textbf{81.1} & \textbf{3.43} & \textbf{0.18} & 93.3 & 0.42 \\
  \midrule
  \multicolumn{7}{@{}l}{\textit{Feedback terms}} \\[2pt]
  w/o target-related rewards & 83.3 & 73.7 & \textbf{3.29} & 0.19 & \textbf{93.3} & \textbf{0.44} \\
  w/o dense penetration penalty & 86.7 & 80.2 & 5.68 & 0.19 & \textbf{93.3} & 0.43 \\
  w/o temporal penalties & 88.3 & 80.8 & 3.51 & 0.29 & \textbf{93.3} & \textbf{0.44} \\
  w/o semantic retention & \textbf{91.7} & \textbf{81.6} & 3.31 & \textbf{0.18} & 88.3 & 0.31 \\
  \bottomrule
 \end{tabular*}
\end{table*}

\paragraph{Feedback training.}
We add IFO to scene-adapted MMG with unchanged scene and target inputs (\cref{tab:ablation}).
SR increases from 85.0\% to 91.7\%, alongside higher contact and lower mean penetration and seam error.
This comparison examines learning from the model's own interaction outcomes when later predictions inherit generated history.

\paragraph{Interaction rewards.}
We separately remove target-related rewards ($\lambda_s,\lambda_g,\lambda_c$), dense penetration ($\lambda_p$), and temporal penalties ($\lambda_f,\lambda_h$) from the full objective (\cref{tab:ablation}).
Without target-related rewards, SR and contact decrease even though mean penetration is lower, indicating that reducing intersections alone does not establish the intended interaction.
Intersections can decrease while the body remains away from the surface needed for sitting or lying.
Removing dense penetration feedback increases mean penetration despite retaining the success gate: the gate rejects excessive intersections, while the dense term penalizes their magnitude throughout the rollout.
Removing temporal penalties raises seam error between generated blocks.
Together, these terms evaluate two temporal scales: foot motion within blocks and continuity between successive blocks.
Because the foot and seam terms are removed together, this comparison measures their combined contribution to temporal consistency.

\subsection{Qualitative Comparison}
\label{sec:qualitative}

\Cref{fig:qualitative-navigation} complements the synthetic benchmark with reconstructed indoor scenes.
In the right-hand example, our character steps beside the protruding seat cushion, while the highlighted baseline poses place the lower leg across its outline.
In \cref{fig:qualitative-sitting}, our pelvis lies over the seat across all three chairs, with placement relative to the backrest especially visible in the middle example.
For lying in \cref{fig:qualitative-lying}, our upper body extends along the sofa support, while the DIMOS examples retain a more upright torso.

In the PROX example in \cref{fig:qualitative-prox}, our route rounds the L-shaped sofa before the body turns into the seat.
In the Replica sofa example in \cref{fig:qualitative-replica}, the approach is followed by lowering the trunk along the cushions into a lying pose.
These transitions from locomotion to support complement the completion and seam measurements in \cref{tab:longterm}.

\subsection{Further Analysis}
\label{sec:further-analysis}

\paragraph{Interaction quality and motion semantics.}
Adding IFO improves interaction scores while lowering action accuracy and APD relative to supervised scene adaptation (\cref{tab:ablation}).
The semantic-retention ablation removes both reference-policy KL and supervised replay ($\lambda_{\mathrm{KL}},\lambda_{\mathrm{sup}}$).
SR remains unchanged at the reported precision and contact increases slightly, but action accuracy and APD decrease further.
KL constrains sampling-transition changes, while replay fits labeled reference motions; together, they limit the loss of action semantics and diversity during feedback optimization.
The action label constrains the type of movement, whereas APD captures variation among motions generated for the same condition.
Their joint decrease suggests more concentrated sampling and weaker action preservation despite improved contact.

\paragraph{Generation efficiency.}
In \cref{tab:efficiency}, SceneIFO and scene-conditioned MMG without IFO have the same latency and peak memory.
IFO changes training, retaining the inference architecture, parameter count, and sampling procedure.
Feedback optimization therefore adds no extra inference steps.
SSOMotion has lower latency, while SceneIFO uses less peak memory.
Generation latency measures computation per motion block; action duration measures simulated task execution.

\begin{table}[!htbp]
 \centering
 \caption{Motion generation latency and peak GPU memory.}
 \label{tab:efficiency}
 \small
 \setlength{\tabcolsep}{4pt}
 \begin{tabular}{@{}lcc@{}}
  \toprule
  Method & Latency (ms)$\downarrow$ & Memory (GB)$\downarrow$ \\
  \midrule
  SSOMotion & \textbf{184.6} & 6.82 \\
  MMG + SCC, no IFO & 211.8 & \textbf{6.14} \\
  SceneIFO & 211.8 & \textbf{6.14} \\
  \bottomrule
 \end{tabular}
\end{table}

\FloatBarrier
\section{Conclusion}
\label{sec:conclusion}

Motion fidelity alone does not ensure successful interaction near obstacles or surfaces that must support the body.
We presented SceneIFO to learn continuous motion generation from the interaction outcomes of its own trajectories.
MMG and SCC combine general motion dynamics with scene and target control, while IFO refines continuous denoising using complete-rollout feedback.
Group-relative updates connect completion, contact, penetration, and temporal consistency to sampling decisions; reference-policy regularization and supervised replay constrain drift in motion semantics and diversity.
Stronger contact can accompany weaker action semantics and reduced diversity, as the ablations show.
The method depends on reliable geometry and action-specific completion predicates.
SceneIFO complements reference supervision and samples successive motion blocks at inference without \mbox{further feedback updates}.
\par

{
    \small
    \bibliographystyle{ieeenat_fullname}
    \bibliography{references}
}

\end{document}